\ifdefined\pdfcompresslevel\pdfcompresslevel=1\relax\fi
\documentclass[10pt,twocolumn,letterpaper]{article}
\usepackage[T1]{fontenc}
\usepackage{newtxtext,newtxmath}
\usepackage[letterpaper,textwidth=6.875in,textheight=8.875in,centering]{geometry}
\usepackage[dvipsnames]{xcolor}
\usepackage{graphicx,amsmath,booktabs}
\usepackage[numbers,sort&compress]{natbib}
\usepackage[format=plain,labelformat=simple,labelsep=period,font=small]{caption}
\usepackage[font=footnotesize,skip=3pt,subrefformat=parens]{subcaption}
\usepackage[hyphens]{url}
\usepackage[shortlabels,inline]{enumitem}
\usepackage{placeins}
\usepackage{float}
\usepackage{cuted}

\usepackage{currfile}

\usepackage{caption}

\usepackage{microtype}

\usepackage[most]{tcolorbox}
\newtcolorbox{planprompt}[1]{
  enhanced,breakable,width=\linewidth,
  colback=black!4,colframe=black!80,colbacktitle=black!80,
  coltitle=white,boxrule=0.7pt,arc=2mm,
  title={#1},title after break={#1 (continued)},
  fonttitle=\normalfont\small,center title,
  fontupper=\normalfont\small,
  left=8pt,right=8pt,top=6pt,bottom=6pt,
  toptitle=3pt,bottomtitle=3pt,
  before skip=8pt,after skip=10pt,
  before upper={\setlength{\parindent}{0pt}\setlength{\parskip}{5pt}}
}

\usepackage{tabularx,array,colortbl}
\definecolor{cvprblue}{rgb}{0.21,0.49,0.74}
\definecolor{seedblue}{rgb}{0.21,0.49,0.74}
\usepackage[breaklinks,colorlinks,allcolors=cvprblue]{hyperref}
\usepackage[capitalize]{cleveref}
\crefname{section}{Sec.}{Secs.}
\Crefname{section}{Section}{Sections}
\newcolumntype{Y}{>{\raggedright\arraybackslash}X}
\newcolumntype{P}[1]{>{\raggedright\arraybackslash}p{#1}}
\newcolumntype{C}{>{\centering\arraybackslash}X}
\newcommand{\headcell}[1]{\begin{tabular}[c]{@{}c@{}}#1\end{tabular}}
\newcommand{\model}{\textsc{SiliconCoder}}

\makeatletter
\renewcommand{\@maketitle}{%
  \newpage\null\vskip .375in
  \begin{center}
    {\fontsize{22}{26}\selectfont\bfseries \@title\par}
    \vspace*{10pt}%
    {\large\lineskip .5em\begin{tabular}[t]{c}\@author\end{tabular}\par}
    \vspace*{4pt}
  \end{center}}
\makeatother
\renewenvironment{abstract}{%
  \centerline{\large\bfseries Abstract}%
  \vspace*{12pt}\noindent\itshape\ignorespaces
}{\par}
\title{SiliconCoder: Learning to Code Professionally\\ across the Semiconductor Design Flow}
\author{%
  Hongcheng Gao$^{1,2,*,\dagger}$\qquad Yipeng Wei$^{3,*}$\qquad Hongda Li$^{4,*}$\qquad Xinyi Zhou$^{5}$\qquad Jianwei Wen$^{3}$\\
  Yi Li$^{3}$\qquad Shuo Sun$^{3}$\qquad Yu Lei$^{3}$\qquad Weiheng Li$^{2}$\qquad Yajiao Wang$^{3}$\\[0.6em]
  {\normalsize $^{1}$Tsinghua University\qquad $^{2}$Zhiman AI\qquad $^{3}$University of Chinese Academy of Sciences}\\[0.15em]
  {\normalsize $^{4}$Tongji University\qquad $^{5}$Beihang University}\\[0.5em]
  {\small $^{*}$Equal contribution\qquad $^{\dagger}$Corresponding author}%
}
\date{}
\hypersetup{pdftitle={SiliconCoder: Learning to Code Professionally across the Semiconductor Design Flow},pdfauthor={Hongcheng Gao, Yipeng Wei, Hongda Li, Xinyi Zhou, Jianwei Wen, Yi Li, Shuo Sun, Yu Lei, Weiheng Li, Yajiao Wang}}
\begin{document}
\maketitle
\begin{abstract}
Large language models (LLMs) are adept at generating general-purpose code but struggle in semiconductor engineering, where programs must follow the interfaces and conventions of specific industrial software, and such code is scarce in general training data. We present \model{}, a 27B code LLM for semiconductor engineering that improves domain coding ability through a knowledge-tree-driven data flywheel and two-stage training. The flywheel maps industrial workflow stages to software packages and organizes each package's functions into a knowledge tree. Model performance on held-out tree-anchored tasks identifies evolving knowledge and capability gaps, guiding multiple rounds of targeted data collection and synthesis of automatically verifiable coding tasks with ground-truth answers. We first distill verified teacher responses, then train on the model's own verified responses once distillation gains plateau. When all samples for a task fail verification, its ground-truth answer guides error diagnosis and repair, yielding verified repair trajectories for training. Across 10 coding benchmarks spanning register-transfer-level (RTL) design, VHDL, Python hardware description languages (HDLs), SPICE netlists, and design-rule scripting, \model{} scores higher than its base model on every benchmark, averaging 70.93\% versus 52.47\% while generating 37.2\% fewer output tokens on average. With about 100$\times$ fewer parameters, it performs on par with its 2.8T-parameter distillation teacher Kimi K3 and beats it on five benchmarks, and outperforms Gemini 3.0 Flash and Claude Sonnet 5.0.
\end{abstract}

\section{Introduction}
\begin{figure}[t]
\centering
\includegraphics[width=\linewidth]{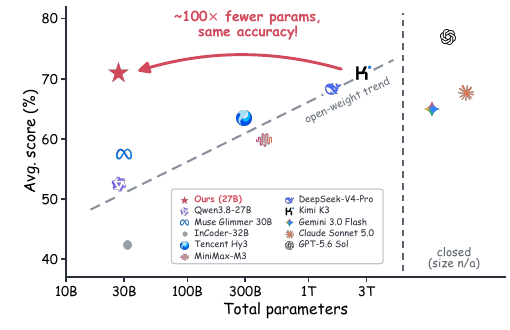}
\vspace{-6mm}
\caption{\textbf{Average score on the 10 benchmarks versus total parameters.} With 27B parameters, \model{} matches Kimi K3 (2.8T). Closed models do not disclose their sizes.}
\label{fig:params_vs_acc}
\vspace{-3mm}
\end{figure}

Programming in semiconductor engineering is tightly bound to specific industrial software. Designers script synthesis, placement and routing, and timing analysis; process and layout engineers work with device models, design rules, and data-format conversion; verification engineers write testbenches and drivers. Correct code must follow the interfaces, semantics, and engineering conventions of the software it targets, yet code that reflects these requirements, together with the knowledge of how to use it, is scarce in general training data. This scarcity limits how well general-purpose code models perform in semiconductor engineering~\citep{liu2023chipnemo,thakur2024verigen}. Existing domain-adapted models concentrate mainly on register-transfer-level (RTL) generation~\citep{thakur2024verigen,liu2024rtlcoder,zhao2024codev} or on driving electronic design automation (EDA) tools~\citep{liu2023chipnemo,wu2024chateda}, leaving much of the workflow's software uncovered. For example, layout scripts must respect tool-specific geometry operations and units.

We present \model{}, a 27B code large language model (LLM) for semiconductor engineering built on Qwen3.8-27B~\cite{qwen3827b}. Across 10 coding benchmarks spanning RTL, VHDL, Python hardware description languages (HDLs), SPICE netlists, and design-rule scripting, it outperforms its base model on each benchmark, with an average score of 70.93\% versus 52.47\%. With roughly 100$\times$ fewer parameters, it performs on par with its 2.8T-parameter distillation teacher Kimi K3~\cite{moonshot2026kimik3} (70.97\%) and surpasses it on five benchmarks (Fig.~\ref{fig:params_vs_acc}); it also outperforms Gemini 3.0 Flash~\cite{gemini3flash} and Claude Sonnet 5.0~\cite{claudesonnet5} and generates 37.2\% fewer output tokens than its base model.

Building such a model requires overcoming two obstacles. First, domain training data must be constructed in a targeted way~\citep{liu2023chipnemo,liu2025craftrtl}. Code-instruction synthesis evolves seed instructions~\citep{wang2023selfinstruct,luo2024wizardcoder} or grounds tasks in open-source snippets~\citep{wei2024magicoder}, but neither organizes knowledge around the functions of specific software. Collecting code by programming language or keyword likewise cannot systematically cover the software and functions used throughout the industrial workflow; snippets taken out of context also fail to convey their interface requirements and engineering constraints. Because the model's capability gaps evolve during training, data construction must keep identifying the software functions on which it falls short and adjust data collection and task synthesis accordingly.

Second, the model must keep improving after teacher distillation. Distilling a strong teacher's demonstrations quickly improves the student~\citep{hinton2015distilling,gu2024minillm,agarwal2024gkd,deepseekr1}, but the gains saturate: the student still fails to solve many tasks reliably even after seeing verified demonstrations for them. Self-training on the student's own verified samples~\citep{zelikman2022star,yuan2023rft,gulcehre2023rest,singh2024beyond} yields no data on tasks where every sample fails, and self-repair driven only by the model's own feedback brings limited gains~\citep{chen2024selfdebug,olausson2024selfrepair}. Subsequent training therefore needs new supervision based on the student's current performance on each task.

\model{} overcomes these obstacles with a knowledge-tree-driven data flywheel that targets evolving capability gaps and a two-stage training pipeline that sustains improvement after distillation gains saturate.

The data flywheel maps stages of the standard semiconductor workflow to their software dependencies and builds a knowledge tree, organized by function, for each package. Agents collect user guides, open-source projects, and real development records, organize curated material under the matching functional nodes, and synthesize automatically verifiable coding tasks with ground-truth answers around each node. Anchoring tasks to functional nodes lets us locate knowledge and capability gaps from held-out validation tasks that the model fails or solves inconsistently. Model performance then drives the next round of collection and synthesis, closing a capability-driven data iteration loop.

The two-stage training first transfers the teacher's capabilities and then tailors supervision to what the student has learned. Stage~1 distills teacher demonstrations that pass verification. Once distillation gains saturate, Stage~2 diagnoses the student's mastery of each task from multiple sampled responses of its own. A low but nonzero pass rate indicates that the student can solve the task but not reliably, so its own verified responses serve as training targets to consolidate the solution. If every sample fails, the task may lie beyond the student's current ability; the ground-truth answer, available only during training as privileged information~\citep{vapnik2009privileged}, then guides the student to diagnose and repair its own failed attempts, and the verified repair trajectories serve as training targets.

Our contributions are:
\begin{itemize}
\item We build \model{}, a 27B model that scores higher than its base model on all 10 domain coding benchmarks (70.93\% versus 52.47\% on average), performs on par with its 2.8T-parameter teacher, and reduces average output tokens by 37.2\%.
\item We organize domain data by the standard industrial workflow and by software function, and use feedback on the model's capabilities at different training stages to drive multiple rounds of targeted data collection and verifiable coding-task synthesis.
\item We first distill verified teacher demonstrations and then continue training on the student's own verified responses and on ground-truth-guided repair trajectories, so the model keeps improving after distillation gains saturate.
\end{itemize}

\section{Related Work}
\noindent\textbf{Data synthesis and self-improvement.}
Strong LLMs synthesize code instruction data from seed tasks or open-source snippets \citep{wang2023selfinstruct,luo2024wizardcoder,wei2024magicoder}. Distillation transfers teacher demonstrations or reasoning traces to a smaller student \citep{hinton2015distilling,deepseekr1}, while self-training uses the model's own filtered samples \citep{yuan2023rft,gulcehre2023rest}. Reinforcement learning with verifiable rewards instead optimizes the policy directly against programmatic checks \citep{shao2024deepseekmath,deepseekr1}, and SCoRe trains multi-turn self-correction with online reinforcement learning \citep{kumar2025score}. STaR also generates rationales conditioned on correct answers after failed attempts and fine-tunes on rationales yielding correct answers \citep{zelikman2022star}. At inference time, Self-Refine iterates self-generated feedback and revision \citep{madaan2023selfrefine}, and Reflexion retains verbal reflections in episodic memory \citep{shinn2023reflexion}, without updating model weights. Curriculum learning orders training examples by difficulty \citep{bengio2009curriculum}, and learning using privileged information exploits information available only during training \citep{vapnik2009privileged}.

\noindent\textbf{Domain models for semiconductor engineering.}
Domain-adapted LLMs target chip design \citep{liu2023chipnemo}, industrial code \citep{industrialcoder}, and engineering agents \citep{gao2026micius}. VeriGen and RTLCoder use domain-specific code datasets for Verilog generation \citep{thakur2024verigen,liu2024rtlcoder}; CodeV uses multi-level code summarization for Verilog and Chisel generation \citep{zhao2024codev}. CraftRTL combines correct-by-construction synthesis with targeted repair data informed by model error patterns \citep{liu2025craftrtl}. OriGen augments RTL code and trains on error-correction data with compiler feedback \citep{cui2024origen}, while BetterV guides decoding with a discriminator \citep{pei2024betterv}. VeriReason and CodeV-R1 apply reinforcement learning with testbench or equivalence-checking rewards to reasoning-enhanced Verilog generation \citep{wang2025verireason,zhu2025codevr1}. These works target Verilog; we cover the software used across the semiconductor workflow and train Stage~2 with supervised fine-tuning (SFT), using ground-truth answers to select verified responses and, as privileged information, to guide repair. Benchmarks cover RTL correctness \citep{verilogeval,rtllm,cvdp}, other HDLs and netlists \citep{vhdl,pyhdl,netlist}, specialized design tasks \citep{rule,pluto,creative,chip}, and agents operating professional engineering software \citep{gao2026engiworld}. These benchmarks probe circuit behavior, netlist connectivity, and layout rules.

\begin{figure*}[t]
    \centering
    \includegraphics[width=\textwidth]{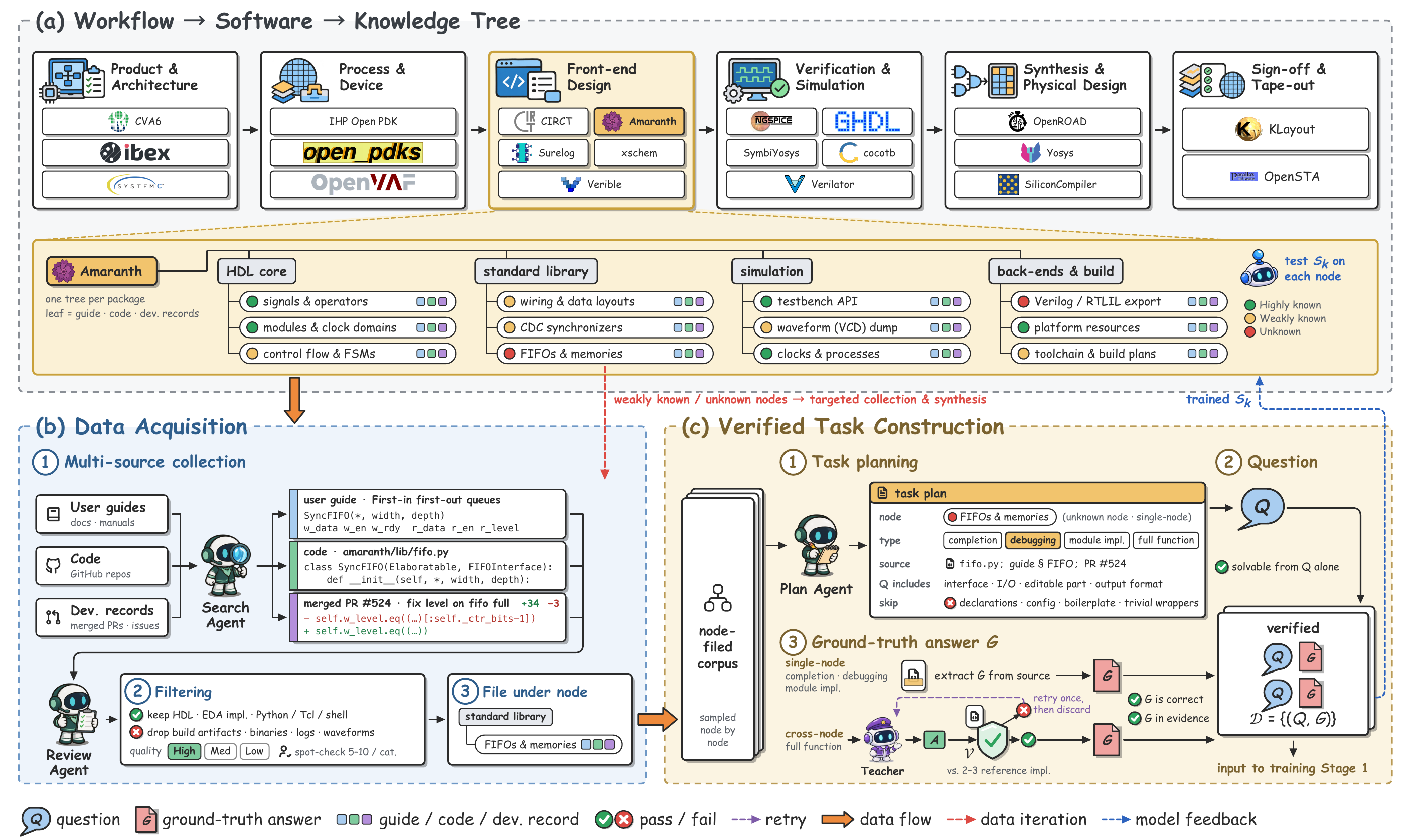}
    \vspace{-2mm}
\caption{
    \textbf{Overview of the knowledge-tree-driven data flywheel.}
    (a) Workflow stages are mapped to their software, and each package is organized into a functional knowledge tree (Amaranth shown; nodes and colors are illustrative). Leaf colors show how well the current model $S_k$ knows each node.
    (b) Agents collect, filter, and file user guides, code, and development records under tree nodes.
    (c) Tasks planned on each node yield verified pairs $\mathcal D=\{(Q,G)\}$ of questions and ground-truth answers, the input to Stage~1 of training (Fig.~\ref{fig:training}).
    Weakly known and unknown nodes drive further collection and synthesis.
    }
    \label{fig:software_tree_pipeline}
\vspace{-3mm}
\end{figure*}
\section{Software Knowledge Trees}
\label{sec:method}
The data flywheel (Secs.~\ref{sec:method}--\ref{sec:synthesis}) maps the industrial workflow to software packages, organizes each package into a functional knowledge tree (this section), and synthesizes verifiable coding tasks with ground-truth answers around its nodes (Sec.~\ref{sec:synthesis}). Model failures on a held-out validation split identify underlearned functions and guide subsequent data collection and task synthesis (Sec.~\ref{sec:flywheel}).

Figure~\ref{fig:software_tree_pipeline} presents
the overall semiconductor software taxonomy and
the corresponding data construction pipeline.

\subsection{Workflow-to-Software Mapping}
We partition the semiconductor design workflow into six stages: product and architecture; process and device; front-end design; verification and simulation; synthesis and physical design; and sign-off and tape-out (Fig.~\ref{fig:software_tree_pipeline}a). Each stage is mapped to its software, with packages linked by their inputs and outputs, making coverage traceable by software function. Collection concentrates on 21 open-source chip-design and EDA packages: CVA6, Ibex, and SystemC for product and architecture; IHP Open PDK, open\_pdks, and OpenVAF for process and device; CIRCT, Amaranth, Surelog, xschem, and Verible for front-end design; ngspice~\cite{ngspice}, GHDL, SymbiYosys, cocotb, and Verilator for verification and simulation; Yosys~\cite{yosys}, OpenROAD~\cite{ajayi2019openroad}, and SiliconCompiler for synthesis and physical design; and KLayout~\cite{klayout} and OpenSTA for sign-off.

\subsection{Per-Package Knowledge Trees}
Each package has a separate tree whose internal nodes partition it by function; for Amaranth (Fig.~\ref{fig:software_tree_pipeline}a), these are the HDL core, standard library, simulation, and back-ends and build. Codex~\cite{openai2025codex} agents crawl GitHub and other public sources and file their summaries under matching nodes. Each leaf combines \emph{code snippets}, \emph{user-guide passages}, and \emph{development records}: implementations and usage examples are thus paired with interface contracts, intended behavior, and development history. This context supplies requirements and engineering constraints for task synthesis. Separate trees preserve package-specific conventions and prevent tasks from mixing incompatible tool semantics.

\subsection{Corpus Collection and Filtering}
The corpus contains 1,403 repository-category entries across 21 software packages; 1,115 contribute retained files. Filtering retains HDL, EDA implementations, and engineering scripts in Python, Tcl, and shell with clear functions, complete semantics, and nontrivial logic suitable for task construction. It excludes build artifacts, binaries, logs, waveforms, generated boilerplate, and external dependencies. Code is graded high, medium, or low quality; only high-quality code enters synthesis. Two model passes perform extraction and cross-checking, followed by manual checks of 5--10 repositories per category. Ordinary comments are removed; strings, docstrings, license files, and functionally necessary comments are preserved.

\section{Verifiable Task Synthesis and Data Iteration}
\label{sec:synthesis}
\emph{Notation.} $Q_i$ is a synthesized question, $G_i$ its ground-truth answer, and $\mathcal D=\{(Q_i,G_i)\}$ the set of verified question--answer pairs; $T$, $A$, and $R$ denote a reasoning trace, final answer, and reflection. The teacher is $\mathcal M_{\mathrm T}$ (Kimi K3~\cite{moonshot2026kimik3}), the verifier $\mathcal V$ is GPT-6 Astra~\cite{openai2026gpt6astra}, and the students are $S_1$ and $S_2$. Given a question, candidate response, and $G_i$, $\mathcal V$ decides whether the response satisfies the task.

\subsection{Task Types and Sampling}
Tasks are synthesized independently within each software tree and anchored to sampled functional nodes. A Codex agent inspects sampled code to select among four task types (code completion, debugging, module implementation, and full-function implementation). Sampling rotates across nodes, skipping used files and duplicate source hashes.

\emph{Single-node} tasks (code completion, debugging, and module implementation) use one leaf, with removed or mutated code as the reference for checking answers. \emph{Cross-node} tasks (full-function implementation) compose functions from several leaves of the same tree into a long, complex task. They have no single reference, but two or three reference implementations each covering part of the required behavior. From a seed leaf, we retrieve leaves with the closest functional descriptions to combine functions used together, excluding those sharing its source hash or normalized summary.

\subsection{Self-Contained Questions and Ground-Truth Answers}
\label{sec:qg}
\noindent\textbf{Self-contained questions.}
Given the task type selected by the Codex agent, GPT-6 Astra plans the target function from the sampled code, then writes the question from that plan. Questions specify all inputs, interfaces, contracts, observable requirements, edit boundaries, and output formats needed without the source; the generator abstains when decisive evidence is missing. GPT-6 Astra then reviews each question alone to confirm that it is \emph{solvable from $Q_i$ alone}, i.e., self-contained, unambiguous, and free of answer leakage.

\noindent\textbf{Ground-truth answers.}
For each cross-node task, the teacher generates a candidate implementation for $Q_i$, and $\mathcal V$ checks it against the two or three source implementations. If the first candidate fails verification, the teacher generates a second candidate, which $\mathcal V$ checks in the same way. The first candidate that passes becomes $G_i$. If both candidates fail, we discard the task.

Once $G_i$ is established, GPT-6 Astra reviews each pair $(Q_i,G_i)$. It checks that $G_i$ satisfies every requirement in $Q_i$ and that the private source evidence supports both $G_i$ and the factual claims in $Q_i$. For pairs that pass this review, the teacher then attempts to solve $Q_i$ to produce a demonstration (Sec.~\ref{sec:training}). We include the pair in $\mathcal D$ if at least one of up to $K=3$ attempts passes verification.

\begin{figure}[t]
\centering
\includegraphics[width=\linewidth]{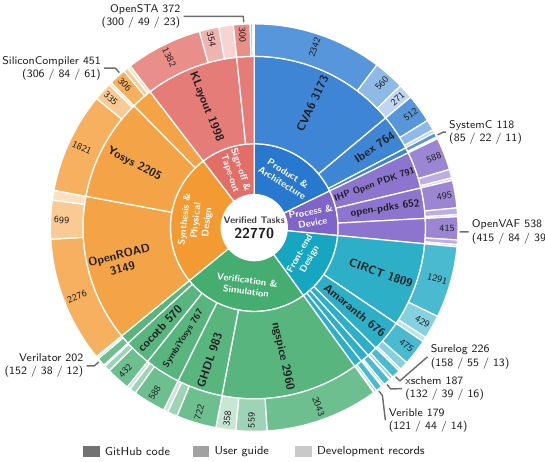}
\vspace{-2mm}
\caption{\textbf{Distribution of the 22,770 verified tasks (19,354 training and 3,416 validation).} Rings, inside out: workflow stage, software package (21 total), and evidence source (dark to light: GitHub code, user guides, development records). Small packages are labeled outside the ring.}
\label{fig:distribution}
\vspace{-3mm}
\end{figure}

\begin{figure*}[t]
\centering
\includegraphics[width=\textwidth]{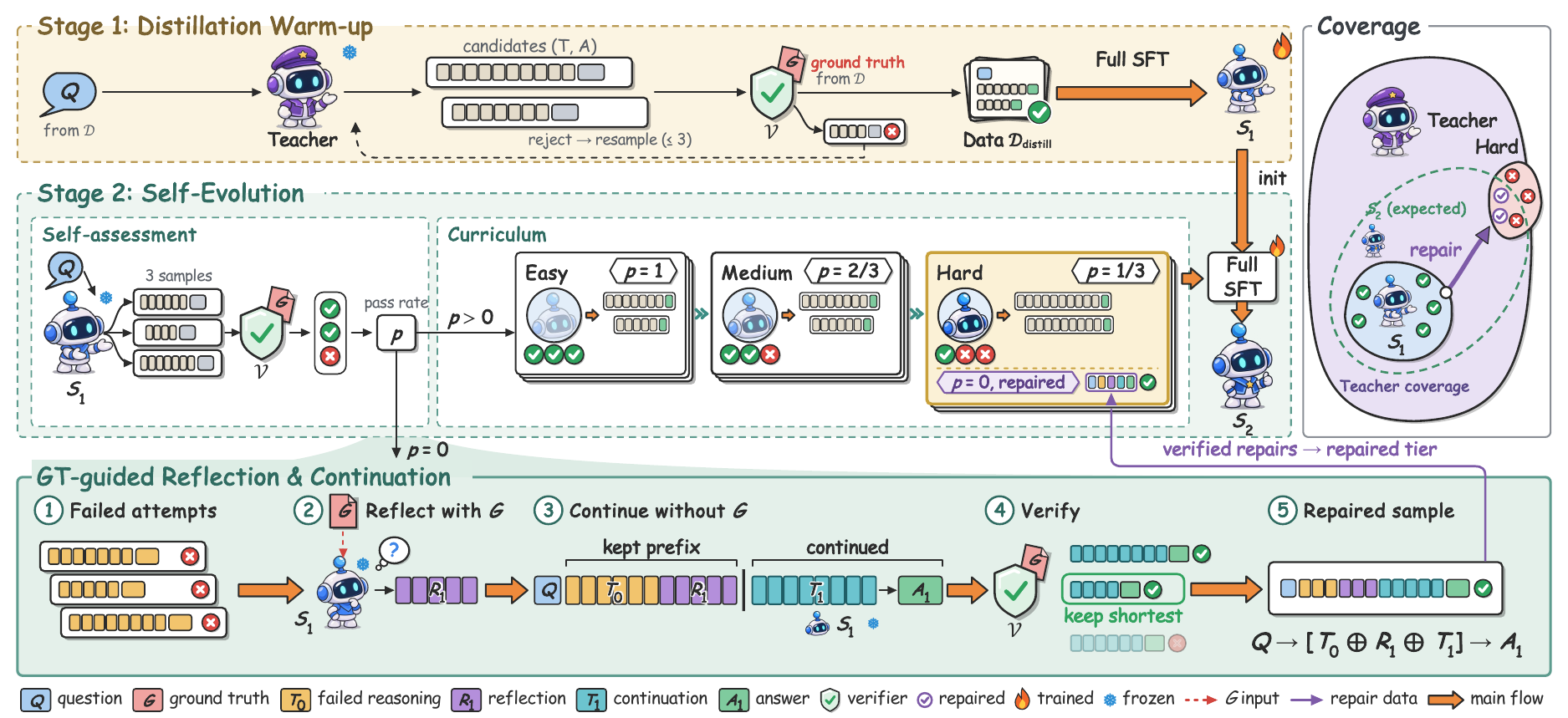}
\vspace{-2mm}
\caption{\textbf{Two-stage training.} Stage~1 distills teacher demonstrations verified by $\mathcal V$ against $G$ into $S_1$. Stage~2 tiers tasks by $S_1$'s pass rate over three samples, keeps $S_1$'s own verified responses on solvable tasks, and repairs failed tasks by reflecting with $G$ and then continuing without it; the loss covers only $R_1$, $T_1$, and $A_1$. A pass-rate curriculum that shifts weight from easy-tier replay to harder tiers yields $S_2$.}
\label{fig:training}
\vspace{-3mm}
\end{figure*}

\subsection{Capability-Driven Data Iteration}
\label{sec:flywheel}
We split the verified pairs of each functional node into a training split (85\%) and a validation split $\mathcal D_{\mathrm{val}}$ (15\%); stratifying by node keeps every function represented in both. At each round, we sample the current model on $\mathcal D_{\mathrm{val}}$ and verify responses against $G_i$. Validation tasks solved inconsistently or failed on every sample are aggregated to their nodes, locating gaps in software knowledge and usage. Agents collect additional user-guide passages, code examples, and development records for these functions and synthesize new tasks through the same review and verification pipeline; the new tasks are split by node in the same proportions. Stage~2 applies the same pass-rate measurement to training-split tasks to set supervision (Sec.~\ref{sec:training}).
We run four rounds of this iteration; Sec.~\ref{sec:ablation} reports the model's average score at each round. Overall, $\mathcal D$ contains 22,770 verified tasks, split by node into 19,354 for training and 3,416 for validation. Figure~\ref{fig:distribution} shows that they cover every stage from architecture to sign-off. Synthesis and physical design (5,805 examples) and verification (5,482) contribute the most; CVA6, OpenROAD, and ngspice are the largest individual sources.

\section{Two-Stage Training}
\label{sec:training}
We first distill verified teacher demonstrations~\citep{deepseekr1}, then tailor supervision to the student's performance after distillation plateaus (Fig.~\ref{fig:training}; Table~\ref{tab:abl_train}). The ground-truth answer $G$ filters teacher demonstrations in Stage~1. In Stage~2, it selects the student's successful responses and, as privileged information~\citep{vapnik2009privileged} available only during training, guides repair when every sample fails.

\subsection{Stage~1: Verified Teacher Distillation}
\noindent\textbf{Verified demonstrations.}
For each reviewed pair $(Q_i,G_i)$, the teacher $\mathcal M_{\mathrm T}$ generates a trace and answer from $Q_i$ alone, seeing neither source code nor $G_i$, and $\mathcal V$ checks both against $G_i$, with up to $K=3$ attempts:
\begin{align}
(T_i^{(k)},A_i^{(k)})&\sim \mathcal M_{\mathrm T}(\cdot\mid Q_i),\quad k=1,\dots,K,\\
k_i&=\min\{k:\mathcal V(Q_i,T_i^{(k)},A_i^{(k)};G_i)=1\}.
\end{align}
$\mathcal V$ rejects an attempt with an uncorrected consequential reasoning error even if its final answer is correct. Tasks with no passing attempt are excluded from $\mathcal D$. For each training-split task we keep the first passing attempt $(Q_i,T_i^{(k_i)},A_i^{(k_i)})$; these examples form the distillation set $\mathcal D_{\mathrm{distill}}$.

\noindent\textbf{Objective.}
We fine-tune the student $p_\theta$, with trainable parameters $\theta$, on $\mathcal D_{\mathrm{distill}}$. Each example $(Q,T,A)$ is serialized with the chat template into a token sequence $x=(x_1,\dots,x_{|x|})$: $Q$ forms the user turn, and the teacher reasoning $T$, wrapped in \texttt{<think>} tags, followed by the answer $A$ forms the assistant turn. We minimize the negative log-likelihood of the assistant tokens:
\begin{equation}
\mathcal L(\theta)=-\frac{\sum_{x\in\mathcal B}\sum_t m_t\log p_\theta(x_t\mid x_{<t})}
{\sum_{x\in\mathcal B}\sum_t m_t},
\label{eq:sft}
\end{equation}
where $\mathcal B$ is a mini-batch of sequences, $x_t$ is the $t$-th token of $x$, $x_{<t}$ is its prefix, and the mask $m_t\in\{0,1\}$ equals 1 only for assistant tokens, so the loss is averaged over supervised tokens. We denote the resulting student $S_1$.

\begin{table*}[t]
\centering
\caption{\textbf{Results on 10 semiconductor coding benchmarks, grouped by task domain and model availability.} Higher scores are better. \textbf{Bold} and \underline{underlining} indicate the best and second-best scores in each column. Avg. is the unweighted mean over all 10 benchmarks. \model{} is the final Stage-2 model $S_2$; the gray row reports the Stage-1 checkpoint $S_1$ for reference and is excluded from the bold and underline ranking.}
\label{tab:main}\vspace{-1mm}
\begingroup
\fontsize{8}{9.5}\selectfont
\setlength{\tabcolsep}{2pt}
\renewcommand{\arraystretch}{1.10}
\newcommand{\benchhead}[1]{\headcell{#1}}
\newcommand{\modelgroup}[1]{\multicolumn{12}{@{}l}{\color{seedblue!65!black}\bfseries #1}\\[1pt]}
\begin{tabularx}{\linewidth}{@{}>{\raggedright\arraybackslash}p{2.65cm}*{10}{C}>{\centering\arraybackslash}X@{}}
\toprule
& \multicolumn{3}{c}{\textbf{RTL design \& completion}}
& \multicolumn{3}{c}{\textbf{HDLs \& netlists}}
& \multicolumn{4}{c}{\textbf{Specialized design tasks}}
& \textbf{Overall}\\
\cmidrule(lr){2-4}\cmidrule(lr){5-7}\cmidrule(lr){8-11}\cmidrule(l){12-12}
\textbf{Model}
& \benchhead{CVDP\\static}
& \benchhead{Verilog\\Eval-v2}
& \benchhead{RTLLM\\v2}
& \benchhead{VHDL\\Bench}
& \benchhead{PyHDL\\Eval}
& \benchhead{Netlist\\Bench}
& Pluto
& \benchhead{Rule2\\DRC}
& \benchhead{Creativ\\Eval}
& \benchhead{Chip\\Bench}
& \textbf{Avg.}\\
\midrule
\modelgroup{Closed-source models}
Gemini 3.0 Flash & 56.95 & 50.48 & \textbf{79.07} & \textbf{86.89} & \underline{67.06} & 68.96 & \underline{76.72} & 32.10 & 85.00 & 47.37 & 65.06 \\
Claude Sonnet 5.0 & 59.27 & 66.56 & 69.77 & 83.50 & 60.62 & 79.42 & 72.41 & 44.30 & 84.17 & \underline{57.14} & 67.72 \\
GPT-5.6 Sol & \textbf{65.89} & \textbf{94.21} & \textbf{79.07} & \underline{84.47} & \textbf{74.50} & 75.62 & \textbf{79.31} & \textbf{75.50} & \textbf{94.17} & 46.62 & \textbf{76.94} \\
\midrule
\modelgroup{Open-weight models}
InCoder-32B & 33.11 & 60.13 & 60.47 & 69.90 & 30.56 & 39.41 & 38.79 & 6.50 & 55.00 & 30.08 & 42.40 \\
Qwen3.8-27B & 43.71 & 77.81 & 65.12 & 70.87 & 19.64 & 69.81 & 62.07 & 4.90 & 71.67 & 39.10 & 52.47 \\
Muse Glimmer 30B & 39.40 & 82.64 & 65.12 & 73.79 & 49.80 & 83.05 & 64.66 & 5.80 & 70.83 & 40.60 & 57.57 \\
MiniMax-M3 & 57.95 & 81.35 & \underline{76.74} & 71.84 & 35.22 & 75.62 & 68.10 & 12.80 & 71.67 & 46.62 & 59.79 \\
Tencent Hy3 & \underline{59.60} & 88.42 & 74.42 & 75.24 & 41.47 & 82.84 & 68.10 & 16.10 & 78.33 & 50.38 & 63.49 \\
DeepSeek-V4-Pro & 57.28 & 89.71 & \textbf{79.07} & 83.50 & 53.67 & 77.97 & 68.10 & 34.60 & \underline{88.33} & 50.38 & 68.26 \\
Kimi K3 & 57.28 & \underline{91.32} & 74.42 & 83.01 & 61.90 & \textbf{85.31} & 68.97 & 44.80 & 83.33 & \textbf{59.40} & \underline{70.97} \\
\midrule
\textcolor{gray}{\model{} ($S_1$)} & \textcolor{gray}{51.32} & \textcolor{gray}{84.57} & \textcolor{gray}{76.74} & \textcolor{gray}{77.18} & \textcolor{gray}{67.26} & \textcolor{gray}{86.93} & \textcolor{gray}{68.10} & \textcolor{gray}{42.00} & \textcolor{gray}{76.67} & \textcolor{gray}{47.37} & \textcolor{gray}{67.81} \\
\rowcolor{seedblue!10}
\textcolor{seedblue!65!black}{\textbf{\model{}}} & \underline{59.60} & 87.46 & \textbf{79.07} & 77.67 & 65.77 & \underline{83.82} & 75.00 & \underline{49.70} & 80.83 & 50.38 & 70.93 \\
\bottomrule
\end{tabularx}
\endgroup
\vspace{-3mm}
\end{table*}
\subsection{Stage~2: Self-Selection and Ground-Truth-Guided Repair}
\begin{table}[!tbp]
\vspace{-2mm}
\caption{\textbf{Stage-2 pass-rate curriculum:} tasks per tier and samples per phase, integrating the interpolated sampling ratios over each phase.}
\label{tab:schedule}\vspace{-1mm}\centering\footnotesize
\setlength{\tabcolsep}{3.5pt}
\begin{tabular}{@{}lcrrrrr@{}}
\toprule
Tier & $p$ & Tasks & Phase 1 & Phase 2 & Phase 3 & Samples\\
\midrule
Easy & $1$ & 3,651 & 3,344 & 2,504 & 1,493 & 7,341\\
Medium & $\tfrac23$ & 519 & 366 & 542 & 535 & 1,443\\
Hard & $\tfrac13$ & 354 & 199 & 317 & 330 & 846\\
Repaired & $0$ & 164 & 72 & 121 & 130 & 323\\
\midrule
Total & & 4,688 & 3,981 & 3,484 & 2,488 & 9,953\\
Training progress & & & 0--40\% & 40--75\% & 75--100\% & \\
Easy (replay) share & & & 84.0\% & 71.9\% & 60.0\% & 73.8\%\\
\bottomrule
\end{tabular}
\end{table}

\noindent\textbf{Self-assessment.}
Analogous to the validation diagnosis of Sec.~\ref{sec:flywheel}, we draw a random subset of tasks uniformly from the Stage-1 training split. $S_1$ samples each three times, and $\mathcal V$ checks each answer against $G_i$. The empirical pass rate $p_i\in\{0,\tfrac13,\tfrac23,1\}$ defines three solvable tiers, easy ($p_i=1$), medium ($p_i=\tfrac23$), and hard ($p_i=\tfrac13$), and leaves the unsolved tasks ($p_i=0$), which $S_1$ still fails despite prior exposure to their teacher demonstrations.

\noindent\textbf{Self-selection.}
For each task with $p_i>0$, we select one of $S_1$'s verified responses from its three self-assessment samples~\citep{yuan2023rft,gulcehre2023rest} once before training, so no additional sampling is needed. This self-selection consolidates inconsistently produced solutions on the medium and hard tiers; the easy tier serves as replay.

\noindent\textbf{Ground-truth-guided repair.}
For unsolved tasks, we replace failed responses with verified repair trajectories. Dropping the task index $i$, the $K=3$ rejected attempts are
\begin{equation}
(T_0^{(k)},A_0^{(k)})\sim S_1(\cdot\mid Q),\quad k=1,\dots,K,
\end{equation}
where subscripts denote rounds and superscripts denote independently repaired attempts.

\emph{Reflection.} Given $Q$, its failed trace and answer, and $G$, $S_1$ writes a first-person diagnosis:
\begin{equation}
R_1^{(k)}\sim S_1(\cdot\mid Q,T_0^{(k)},A_0^{(k)},G).
\end{equation}
The reflection identifies faulty assumptions, implementation defects, or omissions against task requirements, excluding stylistic differences from $G$.

\emph{Continuation.} $S_1$ resumes from its original trace concatenated with the reflection, generating further reasoning and a corrected answer:
\begin{equation}
(T_1^{(k)},A_1^{(k)})\sim S_1(\cdot\mid Q,\;T_0^{(k)}\oplus R_1^{(k)}).
\end{equation}
Here $G$ is withheld and influences continuation only through the diagnosis.

\emph{Verification.} $\mathcal V$ checks each $A_1^{(k)}$ against $G$. We keep the passing repair with the shortest output per task, with reasoning $T_0^{(k)}\oplus R_1^{(k)}\oplus T_1^{(k)}$ and answer $A_1^{(k)}$; these trajectories retain the mistake and its correction and form a fourth, \emph{repaired} tier. A task whose $K$ repairs all fail would be discarded; in practice, every unsolved task yielded at least one passing repair.

\noindent\textbf{Pass-rate curriculum.}
Stage~2 draws training samples from the easy, medium, hard, and repaired tiers with replacement, using tier probabilities that depend on global training progress and continuously shift weight toward the harder tiers in an easy-to-hard curriculum~\citep{bengio2009curriculum}. The target easy:medium:hard:repaired ratio is 90:6:3:1 at the start of training, 75:14:8:3 at the midpoint, and 55:24:15:6 at the end, interpolated linearly over global training steps. Table~\ref{tab:schedule} gives the per-tier counts over three phases (0--40\%, 40--75\%, and 75--100\% of the steps); the easy-tier share falls from 84.0\% to 60.0\%.

\noindent\textbf{Optimization.}
Stage~2 continues full SFT from $S_1$ with the objective in Eq.~\eqref{eq:sft}, following the curriculum sampling. For self-selected examples, $m_t$ covers the whole assistant turn as in Stage~1. For a repaired example $x=Q\oplus T_0\oplus R_1\oplus T_1\oplus A_1$, the mask supervises only the repair:
\begin{equation}
m_t=\mathbf{1}\!\left[x_t\in R_1\oplus T_1\oplus A_1\right],
\label{eq:repair_mask}
\end{equation}
so $Q$ and the failed trace $T_0$ condition the prediction but receive no gradient. This yields the final \model{} ($S_2$), whose results are reported in Table~\ref{tab:main}.

\section{Experiments}
\label{sec:exp}
\begin{table*}[!tp]
\centering
\begin{minipage}[t]{0.485\textwidth}
\centering
\caption{\textbf{Task-synthesis ablation.} Each variant removes one component; all use the Stage-1 recipe on 4,000 examples. \textbf{Bold}: best per row.}
\label{tab:abl_data}\vspace{-1mm}
\footnotesize
\setlength{\tabcolsep}{3.5pt}
\begin{tabular}{@{}lccccc@{}}
\toprule
Benchmark & \headcell{Random\\sampling} & \headcell{Single-\\node} & \headcell{Code\\only} & \headcell{No\\verif.} & Full\\
\midrule
CVDP-static & 52.98 & 41.72 & \textbf{53.97} & 51.66 & 48.01\\
VerilogEval-v2 & \textbf{84.89} & 79.74 & 80.06 & 81.67 & 82.32\\
RTLLM-v2 & \textbf{74.42} & 65.12 & 67.44 & \textbf{74.42} & \textbf{74.42}\\
\addlinespace[2pt]
VHDLBench & 58.74 & 68.45 & 71.36 & 67.48 & \textbf{74.76}\\
PyHDL-Eval & 19.54 & 57.94 & 12.80 & 22.62 & \textbf{64.58}\\
NetlistBench & 62.17 & 80.53 & 83.26 & 79.89 & \textbf{83.73}\\
\addlinespace[2pt]
Pluto & \textbf{68.97} & 57.76 & 61.21 & 64.66 & 65.52\\
Rule2DRC & 22.80 & \textbf{43.50} & 30.80 & 23.70 & 39.20\\
CreativEval & 72.50 & 66.67 & 73.33 & 70.83 & \textbf{74.17}\\
ChipBench & 44.36 & 44.36 & 45.11 & \textbf{45.86} & 45.11\\
\midrule
Avg. & 56.14 & 60.58 & 57.93 & 58.28 & \textbf{65.18}\\
\bottomrule
\end{tabular}
\end{minipage}\hfill
\begin{minipage}[t]{0.485\textwidth}
\centering
\caption{\textbf{Two-stage training ablation.} Each variant continues from $S_1$ with the same number of updates; $S_2$ is the final model. \textbf{Bold}: best per row.}
\label{tab:abl_train}\vspace{-1mm}
\footnotesize
\setlength{\tabcolsep}{3.5pt}
\begin{tabular}{@{}lcccccc@{}}
\toprule
Benchmark & $S_1$ & \headcell{Cont.\\SFT} & \headcell{Easy\\only} & \headcell{Self-\\sel.} & Repair & $S_2$\\
\midrule
CVDP-static & 51.32 & 53.31 & 50.99 & 53.64 & 50.99 & \textbf{59.60}\\
VerilogEval-v2 & 84.57 & 86.82 & 87.14 & \textbf{88.10} & \textbf{88.10} & 87.46\\
RTLLM-v2 & 76.74 & 72.09 & 76.74 & 72.09 & 76.74 & \textbf{79.07}\\
\addlinespace[2pt]
VHDLBench & 77.18 & 77.18 & 75.24 & 76.21 & \textbf{79.13} & 77.67\\
PyHDL-Eval & 67.26 & 66.96 & \textbf{67.36} & 66.57 & 66.67 & 65.77\\
NetlistBench & \textbf{86.93} & 84.93 & 86.55 & 83.60 & 84.03 & 83.82\\
\addlinespace[2pt]
Pluto & 68.10 & 68.10 & 67.24 & 70.69 & 68.97 & \textbf{75.00}\\
Rule2DRC & 42.00 & 41.30 & 45.90 & \textbf{51.50} & 49.80 & 49.70\\
CreativEval & 76.67 & 73.33 & 75.83 & 79.17 & 73.33 & \textbf{80.83}\\
ChipBench & 47.37 & 49.62 & 45.11 & 48.12 & 48.87 & \textbf{50.38}\\
\midrule
Avg. & 67.81 & 67.36 & 67.81 & 68.97 & 68.66 & \textbf{70.93}\\
\bottomrule
\end{tabular}
\end{minipage}
\vspace{-3mm}
\end{table*}

\subsection{Setup}
\label{sec:setup}
\noindent\textbf{Benchmarks.}
We evaluate 10 benchmarks in three groups (Table~\ref{tab:main}).
\emph{RTL design and completion:} CVDP-static~\cite{cvdp} evaluates non-agentic RTL generation and comprehension, VerilogEval-v2~\cite{verilogeval} uses HDLBits-derived generation and completion tasks, and RTLLM-v2~\cite{rtllm} covers larger hand-crafted designs.
\emph{HDLs and netlists:} VHDLBench~\cite{vhdl} scores VHDL by GHDL simulation, PyHDL-Eval~\cite{pyhdl} covers five Python-embedded HDLs, and NetlistBench~\cite{netlist} checks SPICE recognition and editing through canonical circuit representations.
\emph{Specialized tasks:} Pluto~\cite{pluto} evaluates the hardware efficiency of generated designs; Rule2DRC~\cite{rule} requires KLayout scripts to run and match every labeled layout case; CreativEval~\cite{creative} evaluates creativity in hardware code generation; and ChipBench~\cite{chip} evaluates Verilog generation and debugging, as well as reference-model writing in Python, C++, and SystemC.
All benchmarks use pass@1 accuracy (\%); the overall score is their unweighted mean.

\noindent\textbf{Baselines.}
We compare against proprietary models (Gemini 3.0 Flash~\cite{gemini3flash}, Claude Sonnet 5.0~\cite{claudesonnet5}, and GPT-5.6 Sol~\cite{openai2026gpt56sol}) and open-weight models (DeepSeek-V4-Pro~\cite{deepseekv4pro}, Kimi K3~\cite{moonshot2026kimik3}, Muse Glimmer 30B~\cite{museglimmer30b}, Tencent Hy3~\cite{hy3}, MiniMax-M3~\cite{minimaxm3}, InCoder-32B~\cite{industrialcoder}, and the base Qwen3.8-27B~\cite{qwen3827b}). All models are evaluated in a common framework at maximum reasoning effort, except GPT-5.6 Sol, which uses the ``xhigh'' setting.

\noindent\textbf{Implementation details.}
Both stages fully fine-tune the language-model parameters of Qwen3.8-27B~\cite{qwen3827b}, freezing the vision tower and alignment layers. Stage~1 trains on the 19,354 verified teacher demonstrations of the training split for 5 epochs (204 optimizer updates) with a learning rate of $10^{-4}$, linear decay, and 3\% warmup. Stage~2 self-assesses 4,688 tasks drawn at random from the Stage-1 training split and trains on 9,953 curriculum samples (Table~\ref{tab:schedule}). For repair continuation, we place $T_0\oplus R_1$ in an unclosed assistant thinking segment of the native chat template and resume decoding through a raw completion endpoint. Stage~2 uses a single warmup--stable--decay schedule~\citep{hu2024minicpm} with a peak learning rate of $10^{-4}$: warmup in Phase~1, a constant rate in Phase~2, and decay in Phase~3. Both stages use a global batch of 128 packed sequences, sequence packing at 32,768 tokens, and 16 H200 GPUs.

\begin{figure}[!htbp]\centering
\includegraphics[width=0.76\linewidth]{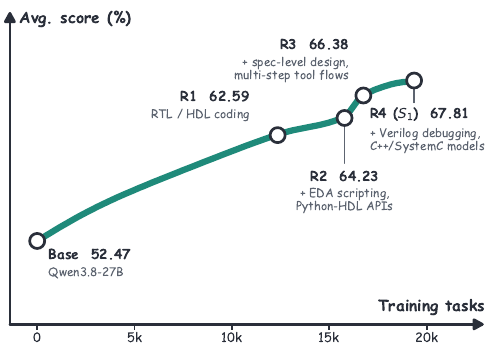}
\vspace{-2mm}
\caption{\textbf{Four rounds of capability-driven data iteration, from the base Qwen3.8-27B to the Stage-1 model $S_1$ (R4).} The curve gives the average score over the 10 benchmarks against the cumulative number of verified training tasks. Notes give the main capabilities targeted in each round.}
\label{fig:rounds}
\vspace{-3mm}
\end{figure}

\subsection{Main Results}
Table~\ref{tab:main} shows that \model{} scores higher than its base model on all 10 benchmarks, raising the mean from 52.47\% to 70.93\% (+18.46 points). With 27B parameters, it comes within 0.04 points of its 2.8T-parameter teacher Kimi K3 (70.97\%), ranking third overall and second among open-weight models. It beats Gemini 3.0 Flash (65.06\%) and Claude Sonnet 5.0 (67.72\%), and leads the similarly sized Muse Glimmer 30B by 13.36 points and domain-specific InCoder-32B by 28.53.

Gains are largest where code must follow the interfaces of specific software. On HDLs and netlists, the group mean rises by 22.31 points, led by PyHDL-Eval (+46.13), whose Python-embedded HDLs such as Amaranth are covered by our knowledge trees; \model{} scores 65.77\% there, the best among open-weight models. On specialized tasks, the group mean rises by 19.54 points, led by Rule2DRC (+44.80), which requires KLayout scripting; \model{} reaches 49.70\%, again the best among open-weight models and second only to GPT-5.6 Sol. On RTL design and completion, where general models are already strong, the group mean rises by 13.16 points; \model{} ties for the best RTLLM-v2 score (79.07\%) and ties for second on CVDP-static (59.60\%). It trails Kimi K3 on the other five benchmarks, most on ChipBench ($-$9.02).

\subsection{Ablation Studies}
\label{sec:ablation}
We trace the gains across data-iteration rounds (Fig.~\ref{fig:rounds}), then ablate task synthesis (Table~\ref{tab:abl_data}) and two-stage training (Table~\ref{tab:abl_train}) on all 10 benchmarks.

\noindent\textbf{Capability-driven data iteration.}
We run four rounds of the loop in Sec.~\ref{sec:flywheel}. Round~1 builds the initial trees with code-grounded tasks, mainly RTL and HDL coding; Round~2 adds user guides and development records, mainly for EDA tool scripting and the APIs of Python-embedded HDLs; Round~3 adds cross-node tasks that compose functions within a package, mainly specification-level design and multi-step tool flows; and Round~4 refills the functions that remain weak, mainly Verilog debugging and behavioral modeling in C++ and SystemC. The training split grows from 12,348 to 15,783, 16,750, and 19,354 tasks, and the average score rises monotonically from 52.47\% for the base model to 62.59\%, 64.23\%, 66.38\%, and 67.81\% ($S_1$), so each round adds a further gain rather than saturating after the first pass; Stage~2 then reaches 70.93\%.

\noindent\textbf{Task synthesis.}
Each variant in Table~\ref{tab:abl_data} removes one synthesis component and is trained with the Stage-1 recipe on 4,000 examples. \emph{Random sampling} replaces tree-guided node selection and retrieval with uniform file sampling within each package and code-embedding retrieval; \emph{Single-node} replaces cross-node tasks with single-node ones; \emph{Code only} drops user guides and development records; and \emph{No verif.}\ keeps the teacher's first sample without checking it against $G$.

Every removal lowers the mean, mostly on non-Verilog benchmarks. Random sampling costs the most ($-$9.04 points, including $-$45.04 on PyHDL-Eval), so node coverage matters most. Code only and No verif.\ cost 7.25 and 6.90 points, again mainly on PyHDL-Eval ($-$51.78 and $-$41.96). The single-node variant scores lower than the full synthesis variant on 9 of the 10 benchmarks, with a 4.60-point drop in the mean.

\noindent\textbf{Two-stage training.}
Every variant in Table~\ref{tab:abl_train} continues from $S_1$ with the same number of optimizer updates. Two controls add no new supervision: \emph{Cont.\ SFT} reuses the Stage-1 demonstrations, and \emph{Easy only} uses $S_1$'s own responses to tasks it already solves. \emph{Self-sel.}\ trains on the medium and hard tiers and \emph{Repair} on the repaired tier, both replaying the easy tier; $S_2$ combines them under the curriculum.

More training alone does not help: the two controls change the mean by $-$0.45 and 0.00. Self-selection adds 1.16 points, and repair adds 0.85 from only 164 repaired tasks. Combining both, $S_2$ reaches an average of 70.93\% (+3.12 over $S_1$), gaining on eight of ten benchmarks, led by CVDP-static (+8.28), Rule2DRC (+7.70), and Pluto (+6.90). The two sources are thus complementary: together they add more than the sum of their separate gains.

\begin{figure}[!tbp]
\centering
\includegraphics[width=\linewidth]{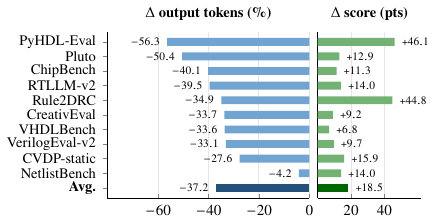}
\caption{\textbf{Reasoning efficiency of \model{} vs.\ Qwen3.8-27B.} \model{} uses fewer output tokens and scores higher on every benchmark. Left: relative token change; right: score change (Table~\ref{tab:main}). Rows are sorted by token reduction.}
\label{fig:efficiency}
\end{figure}

\subsection{Reasoning Efficiency}
\label{sec:efficiency}
\model{} uses 8,432 output tokens per problem on average, including reasoning, versus 13,423 for its base model ($-37.2\%$), while improving every score (Fig.~\ref{fig:efficiency}); savings reach 56.3\% on PyHDL-Eval (+46.13) and 34.9\% on Rule2DRC (+44.80) but only 4.2\% on NetlistBench.

\subsection{Limitations}
\label{sec:limitations}
We train a single 27B model and leave applying the recipe to other model sizes and base models to future work, although neither the flywheel nor the training pipeline is architecture-specific. Both stages also use supervised fine-tuning only. Because every synthesized task is automatically verifiable, reinforcement learning with verifiable rewards on top of $S_2$ is a natural extension that may bring further gains.

\section{Conclusion}
We presented \model{}, a 27B code LLM for semiconductor engineering. A knowledge-tree-driven data flywheel organizes software functions into knowledge trees and uses model failures on held-out tasks to guide task synthesis, and two-stage training follows verified teacher distillation with the student's own verified responses and ground-truth-guided repairs. Across 10 benchmarks, \model{} outperforms its base model by 18.46 points on average while generating 37.2\% fewer tokens and performs on par with its 2.8T-parameter teacher, showing that a mid-sized model trained on data organized around the software engineers actually use can rival far larger models. Extending the knowledge trees to more industrial software and applying the flywheel to agentic, multi-step design flows are natural next steps.

\section*{LLM Usage Statement}
We used Claude (Anthropic) to assist with writing and debugging training, evaluation, and plotting scripts; formatting tables and figures; and searching for and summarizing related work. Claude and Codex (OpenAI) also helped improve the manuscript's grammar, clarity, and concision. All experiments were conducted by the authors, all reported numerical results were taken from logged result files, and all citations were checked against the original sources. The method, experimental design, and conclusions are the authors' own, and the authors take full responsibility for the paper's content.

{\fontsize{9}{10.5}\selectfont
\setlength{\bibsep}{0pt}

}
\clearpage
\appendix
\section*{Supplementary Material}
\noindent This supplement describes how we screen for overlap with benchmark questions (Appendix~\ref{app:embedding_overlap}) and audit verifier-accepted data (Appendix~\ref{app:verifier_reliability}). Appendix~\ref{app:eval_settings} lists the task subsets and decoding settings for each benchmark. Four case studies illustrate the task plans (Appendix~\ref{app:plan_cases}). We also provide the planning prompts (Appendix~\ref{app:repo_prompts}) and the prompts for Stage~2 reflection, continuation, and verification (Appendix~\ref{app:stage2-prompts}).

\section{Benchmark Overlap Screening}
\label{app:embedding_overlap}
We screen benchmark inputs against candidate task samples before the training/validation split using \texttt{BAAI/bge-small-en-v1.5}. The comparison uses the benchmark's exported \texttt{input\_text}, including the problem statement and any embedded code or interfaces, but excludes generic system instructions. Benchmark reference-answer fields are empty in these exports. On the dataset side, user and assistant messages are compared separately. 

\paragraph{Chunking and similarity.}
Both benchmark inputs and dataset messages are split into 1,800-character windows with a stride of 1,200 characters. Each window is tokenized with a maximum of 512 tokens. We use the model's CLS representation and normalize it to unit length before computing cosine similarity. Let $\mathcal C(x)$ denote the character windows of text $x$, and let $e(c)$ denote the normalized CLS embedding of a window after tokenization and truncation. For benchmark input $q_j$, the maximum similarity over a comparison pool $P$ is
\begin{equation}
 s_j(P) = \max_{\substack{c\in\mathcal C(q_j)\\
 i\in P,\ m\in\mathcal M_i\\
 d\in\mathcal C(m)}} e(c)^\top e(d),
\end{equation}
where $\mathcal M_i$ contains the user and assistant messages of task sample $i$.

\begin{table}[!htbp]
\centering
\caption{\textbf{Benchmark questions grouped by overlap screening outcome.} The first bin counts questions with a match above 0.85 before filtering. The remaining questions are grouped by their maximum similarity to the retained pool. The cumulative column includes the first two bins.}
\label{tab:embedding_overlap}
\scriptsize
\renewcommand{\arraystretch}{1.08}
\setlength{\tabcolsep}{3pt}
\begin{tabular}{@{}lrrrrr@{}}
\toprule
Benchmark & Total & $>0.85$ & $[0.80,0.85]$ & $\geq0.80$ & $<0.80$ \\
\midrule
CVDP-static & 302 & 16 & 83 & 99 & 203 \\
VerilogEval-v2 & 311 & 2 & 130 & 132 & 179 \\
RTLLM-v2 & 43 & 2 & 17 & 19 & 24 \\
VHDLBench & 206 & 0 & 63 & 63 & 143 \\
PyHDL-Eval & 1,008 & 0 & 73 & 73 & 935 \\
NetlistBench & 2,342 & 0 & 131 & 131 & 2,211 \\
Pluto & 116 & 0 & 22 & 22 & 94 \\
Rule2DRC & 1,000 & 1 & 235 & 236 & 764 \\
CreativEval & 120 & 0 & 0 & 0 & 120 \\
ChipBench & 133 & 4 & 37 & 41 & 92 \\
\midrule
\textbf{Total} & \textbf{5,581} & \textbf{25} & \textbf{791} & \textbf{816} & \textbf{4,765} \\
\bottomrule
\end{tabular}
\end{table}

\paragraph{Screening results and exclusion rule.}
Across 5,581 benchmark questions, 25 (0.45\%) each had at least one chunk-level cosine similarity strictly greater than 0.85 with a candidate task sample. Before splitting the dataset, we removed all 328 distinct task samples that exceeded this threshold for any of those 25 questions. We split the 22,770 retained samples by functional node into 19,354 training and 3,416 validation samples. Table~\ref{tab:embedding_overlap} counts benchmark questions, with each question counted once in the three disjoint bins.

\paragraph{Exact 5-gram overlap.}
We additionally measure lexical overlap between benchmark questions and individual messages from the post-filtering pool of 22,770 retained samples. Each text is lowercased and tokenized with the regular expression \verb![\w]+|[^\w\s]!, which separates contiguous word characters and individual punctuation marks. Consecutive groups of five tokens form a set, with repeated 5-grams counted once. Benchmark inputs are the exported question text, including embedded code and interfaces. Dataset user and assistant messages are compared individually, including reasoning and code present in assistant messages.

Let $S_5(x)$ denote the set of unique token 5-grams in text $x$. The question coverage of one message $m$ is
\begin{equation}
 C(q,m)=\frac{|S_5(q)\cap S_5(m)|}{|S_5(q)|}.
\end{equation}
For benchmark $B$, Table~\ref{tab:fivegram_overlap} reports
\begin{equation}
 C_B^{\max}=100\%\times\max_{q\in B}\max_{m\in\mathcal M}C(q,m),
\end{equation}
where $\mathcal M$ contains the individual messages in the comparison dataset. Each reported value is the maximum over both questions and single messages, identifying the most overlapping question--message pair in that benchmark. The denominator is the question's unique 5-gram count, making this a directional coverage measure. Across benchmarks, the maximum coverage ranges from 2.93\% to 7.40\%.

\begin{table}[!htbp]
\centering
\caption{\textbf{Maximum question coverage by exact token 5-grams from a single dataset message, maximized over all questions in each benchmark.}}
\label{tab:fivegram_overlap}
\small
\renewcommand{\arraystretch}{1.08}
\setlength{\tabcolsep}{4pt}
\begin{tabularx}{\linewidth}{@{}Xrr@{}}
\toprule
Benchmark & Instances & Max. coverage \\
\midrule
CVDP-static & 302 & 6.27\% \\
VerilogEval-v2 & 311 & 7.40\% \\
RTLLM-v2 & 43 & 4.00\% \\
VHDLBench & 206 & 4.53\% \\
PyHDL-Eval & 1,008 & 5.56\% \\
NetlistBench & 2,342 & 5.74\% \\
Pluto & 116 & 4.00\% \\
Rule2DRC & 1,000 & 2.93\% \\
CreativEval & 120 & 6.51\% \\
ChipBench & 133 & 3.77\% \\
\bottomrule
\end{tabularx}
\end{table}

\section{Human Evaluation of Verifier-Accepted Data}\label{app:verifier_reliability}

We randomly sampled, without replacement, 200 question--answer pairs $(Q,G)$ and 100 teacher-generated final answers $A$ from the respective data pools accepted by GPT-6 Astra $\mathcal V$. Two semiconductor domain experts independently evaluated each sample using the original inputs and necessary context. They assessed QA pairs for question clarity, answerability, and reference-answer correctness, and teacher answers for correctness, relevance, and compliance with task requirements. A third semiconductor domain expert adjudicated disagreements and uncertain cases.

Before adjudication, the raw inter-annotator agreement was $191/200=95.5\%$ for QA pairs and $98/100=98\%$ for teacher answers. After adjudication, 194 QA pairs passed (97\%), as did 93 of the 100 teacher answers (93\%; Table~\ref{tab:human_verifier_audit}).

\begin{table}[!htbp]
\centering
\caption{\textbf{Human spot checks on QA pairs and teacher-generated final answers that passed GPT-6 Astra verification.}}
\label{tab:human_verifier_audit}
\small
\renewcommand{\arraystretch}{1.08}
\setlength{\tabcolsep}{4pt}
\begin{tabularx}{\linewidth}{@{}Xrrr@{}}
\toprule
Sampled data & Audited & Passed & Pass rate \\
\midrule
QA pairs $(Q,G)$ & 200 & 194 & 97\% \\
Teacher answers $A$ & 100 & 93 & 93\% \\
\bottomrule
\end{tabularx}
\end{table}

\section{Benchmark Evaluation Settings}
\label{app:eval_settings}

\begin{table*}[t]
\centering
\caption{\textbf{Frozen benchmark evaluation settings.} All rows use a maximum output length of 65,536 tokens. Subset names reproduce the configuration identifiers.}
\label{tab:benchmark_eval_settings}
\small
\renewcommand{\arraystretch}{1.08}
\setlength{\tabcolsep}{4pt}
\begin{tabularx}{\textwidth}{@{}lrXrrr@{}}
\toprule
Benchmark & Instances & Task subsets and evaluation environment & Temp. & Top-$p$ & Max. tokens \\
\midrule
CVDP-static & 302 & \texttt{default}; HDL sandbox & 0 & 1 & 65,536 \\
VerilogEval-v2 & 311 & \texttt{spec-to-rtl}, \texttt{code-complete-iccad2023}; HDL sandbox & 0 & 1 & 65,536 \\
RTLLM-v2 & 43 & \texttt{default}; HDL sandbox; dataset configuration specifies Icarus Verilog & 0 & 1 & 65,536 \\
VHDLBench & 206 & \texttt{rtllm}, \texttt{verilog-eval}; HDL sandbox & 0 & 1 & 65,536 \\
PyHDL-Eval & 1,008 & Python-embedded HDL tasks; HDL sandbox & 0 & 1 & 65,536 \\
NetlistBench & 2,342 & Multiple subsets including netlist editing and judgment tasks & 0 & 1 & 65,536 \\
Pluto & 116 & \texttt{easy}, \texttt{medium}, \texttt{hard}; Yosys formal sandbox & 0 & 1 & 65,536 \\
Rule2DRC & 1,000 & \texttt{default}; KLayout sandbox & 0 & 1 & 65,536 \\
CreativEval & 120 & \texttt{fluency-originality-base}, \texttt{elaboration}; HDL sandbox & 0.3 & 0.95 & 65,536 \\
ChipBench & 133 & \texttt{generation}, \texttt{debug-zero-shot}; HDL sandbox & 0.85 & 0.95 & 65,536 \\
\bottomrule
\end{tabularx}
\end{table*}
Table~\ref{tab:benchmark_eval_settings} lists the benchmark sizes, configured task subsets and evaluation environments, and decoding parameters in the frozen platform evaluation configuration. Environment names below identify the configured evaluation sandbox; RTLLM-v2 additionally specifies Icarus Verilog in its dataset configuration.

\paragraph{Shared invocation configuration.}
Evaluation is configured as zero-shot (\texttt{fewShot=0}) with seed 42, \texttt{thinking=true}, and model-specific reasoning settings. Reasoning settings follow Sec.~6.1 of the main paper. The timeout is 7,200 seconds, with one retry. The configured context window is 262,144 tokens and the maximum output length is 65,536 tokens. These values describe platform request settings. The frozen user-prompt template is \texttt{\{question\}} for every benchmark: the benchmark question is substituted directly into the user message without few-shot examples. Temperatures and top-$p$ values follow Table~\ref{tab:benchmark_eval_settings}.

\section{Case Studies of Task Planning}
\label{app:plan_cases}
\begingroup
\raggedright
\frenchspacing
\setlength{\parindent}{0pt}
We present four illustrative case studies based on saved task plans, one per task type, to show how source evidence informs task boundaries, behavioral contracts, and acceptance criteria. The English questions and answers below are condensed summaries of the accompanying full Q/A records, which include source context, constraints, and acceptance scenarios. Reported question lengths count Unicode characters in the saved question field, including code, whitespace, and formatting. These examples illustrate task design; membership in the final dataset $\mathcal D$ has not been established from the available records. The fourth example uses a C++17 reference implementation prepared subsequently for the case study, rather than a documented Kimi K3-generated, verifier-accepted dataset answer.

\subsection{Debug: mixed-signedness width extension}
\label{app:case_debug}
\paragraph{Source and construction.}
{\raggedright Plan \texttt{yosys\_\allowbreak debug\_\allowbreak 03603} targets \texttt{SatGen::extendSignalWidth} in Yosys's \texttt{kernel/satgen.h}. It injects a single mutation at line 232, replacing the conjunction of the two operand-signedness flags with a disjunction. Writing these flags as $a_s$ and $b_s$, the private reference uses $a_s \land b_s$, whereas the mutated implementation uses $a_s \lor b_s$.\par}

\paragraph{Task and illustrative behavior.}
The solver must repair incorrect high-bit constraints when binary operands with mixed signedness are extended, while preserving the overload signatures, extension lengths, and forced-signed behavior. With \texttt{forced\_\allowbreak signed=false}, sign extension is enabled only when both operands are signed; otherwise both are zero-extended. For example, with signed operand A and unsigned operand B, extending A's four-bit pattern \texttt{1000} to eight bits should produce \texttt{00001000}. The injected condition instead enables sign extension and produces \texttt{11111000}.

\paragraph{Planned verification and significance.}
Checks cover signed/signed, unsigned/unsigned, both mixed-signedness orders, and forced-signed mode by inspecting the generated SAT high-bit constraints. The mutation preserves syntax and interfaces while changing the modeled arithmetic semantics, illustrating a debugging task whose failure is semantic rather than syntactic.

\par\noindent\textbf{Plan.} Identify a sign-extension error in binary operand width alignment in SAT netlist modeling. Mixed signed and unsigned inputs can produce incorrect constraints on the extended high bits when aligned to a common or output width. Preserve the existing behavior for forced signed mode and for two signed inputs.

\par\noindent\textbf{Question} \textit{(condensed; full question: 11,277 characters).} How should width extension for mixed-signedness inputs be corrected?

\par\noindent\textbf{Answer} \textit{(condensed).} In \texttt{SatGen::extendSignalWidth}, replace the \texttt{||} between the two input signedness checks with \texttt{\&\&}; this condition enables sign extension only when both inputs are signed. Forced signed mode retains its existing behavior.

\subsection{Code completion: topological dependency construction}
\label{app:case_completion}
\paragraph{Source and construction.}
{\raggedright Plan \texttt{yosys\_\allowbreak code\_\allowbreak completion\_\allowbreak 04533} removes lines 83--111 of \texttt{TorderPass::execute} in Yosys's \texttt{passes/cmds/torder.cc}. The 29-line contiguous region is replaced with a TODO placeholder; argument parsing, the surrounding execution framework, and subsequent sorting remain available. The original region is retained as the private reference.\par}

\paragraph{Task and illustrative behavior.}
The missing region scans selected-cell connections, excludes stop ports, canonicalizes signals with \texttt{SigMap}, collects bit-level drivers and users, registers graph nodes, and adds driver-to-user edges. If cell A drives signal $n$ and cell B reads it, the graph must contain $A\rightarrow B$, including when signal aliases require normalization. A port excluded by \texttt{-stop} must not contribute dependencies. Explicit stop rules remain active with or without \texttt{-noautostop}; the latter only disables automatic stop-port filtering.

\paragraph{Planned verification and significance.}
The plan proposes linear dependencies, multiple drivers and users, explicit and automatic stop rules, aliases, and combinational cycles, with cell order and loop groups as observable criteria. Leaving the placeholder should omit required nodes or edges; restoring the reference should satisfy these checks. The hole is a bounded connection-to-graph algorithm whose behavior is constrained by both preceding configuration and subsequent graph processing.

\par\noindent\textbf{Plan.} Complete the contiguous code in \texttt{TorderPass::execute} that traverses selected cell connections and constructs a topological dependency graph, so that subsequent ordering follows signal drivers while respecting explicit and automatic stop ports.

\par\noindent\textbf{Question} \textit{(condensed; full question: 4,150 characters).} How should the dependency graph between selected cells be completed?

\par\noindent\textbf{Answer} \textit{(condensed).} Traverse cell ports, skip stop ports, normalize signals, and create driver-to-user edges for each signal bit.

\subsection{Module implementation: flip-flop control unmapping}
\label{app:case_module}
\paragraph{Source and construction.}
{\raggedright Plan \texttt{yosys\_\allowbreak module\_\allowbreak implementation\_\allowbreak 04668} targets \texttt{DffunmapPass::execute} in Yosys's \texttt{passes/techmap/dffunmap.cc}. The saved reference spans lines 46--102; the scaffold removes body lines 48--101 while preserving the signature, braces, pass registration, surrounding class, and dependency interfaces. Here, a module-implementation task covers a complete cohesive method.\par}

\paragraph{Task and illustrative behavior.}
The solver must restore option parsing, selection handling, control unmapping, and emission. Default mode invokes \texttt{unmap\_\allowbreak ce\_\allowbreak srst()} for clocked built-in flip-flops with clock enable (CE) or synchronous reset. The options \texttt{-ce-only} and \texttt{-srst-only} respectively invoke \texttt{unmap\_\allowbreak ce()} and \texttt{unmap\_\allowbreak srst()} on eligible targets; using both options must raise an error before structural transformation. Only selected modules and cells are considered, and only transformed objects are emitted. For a flip-flop with both controls, \texttt{-ce-only} must remove CE while retaining synchronous reset; unselected cells must remain unchanged.

\paragraph{Planned verification and significance.}
Checks cover all three modes, option conflicts, selection boundaries, skipped cells, and equivalence of enable/reset priorities and reset values. The task restores the complete path from command arguments to netlist modification, including paths that must have no side effects, rather than filling an internal fragment or reimplementing the dependency's unmapping algorithms.

\par\noindent\textbf{Plan.} Complete \texttt{DffunmapPass::execute} to parse the \texttt{dffunmap} options and transform selected flip-flops. Recognize \texttt{-ce-only} and \texttt{-srst-only}, reject their simultaneous use, and traverse only selected modules and cells. For clocked built-in flip-flops, unmap clock enable, synchronous reset, or both according to the selected mode, move the control semantics to input multiplexing logic, and re-emit the transformed flip-flop through \texttt{FfData}.
\par\noindent\textbf{Question} \textit{(condensed; full question: 3,468 characters).} How should \texttt{DffunmapPass::execute} be implemented?

\par\noindent\textbf{Answer} \textit{(condensed).} Parse the mutually exclusive options, select clocked built-in flip-flops, call \texttt{unmap\_ce()}, \texttt{unmap\_srst()}, or \texttt{unmap\_ce\_srst()} according to the mode, and emit each transformed flip-flop.

\subsection{Full-function implementation: target-aware synthesis pipeline}
\label{app:case_feature}
\paragraph{Materials and construction.}
Plan \texttt{yosys\_feature\_implementation\_04793} uses three materials from the same Yosys repository: \texttt{techlibs/\allowbreak ice40/\allowbreak synth\_ice40.cc} for staged synthesis orchestration and resource switches; \texttt{techlibs/\allowbreak quicklogic/\allowbreak synth\_quicklogic.cc} for target-family mapping and default timing parameters; and \texttt{techlibs/\allowbreak nanoxplore/\allowbreak synth\_nanoxplore.cc} for independent memory, carry, I/O, and register-legalization controls. The three same-repository materials provide complementary evidence for a unified target-aware synthesis task.

\paragraph{Task contract.}
The component accepts \texttt{FlowRequest}, mutable \texttt{FlowState}, a target-configuration registry, \texttt{CommandExecutor}, and \texttt{ArtifactSink}. It advances through the fixed stages \texttt{Prepare}, \texttt{MapMemory}, \texttt{MapArithmetic}, \texttt{MapRegisters}, \texttt{MapLogic}, \texttt{Finalize}, and \texttt{Emit}. A request must begin at the recorded next stage and advance through a contiguous interval. Timing parameters resolve in the order request override, design metadata, then target default. Resource policies use \texttt{Auto}, \texttt{Disable}, or \texttt{Require}.

\paragraph{Coupled behavior and illustrative scenario.}
The pipeline combines target capabilities, resource policy, atomic commit, and idempotent retry. For a target without a dedicated multiplier, \texttt{Auto} selects generic logic, while \texttt{Require} fails before any command is executed. \texttt{Disable} disables the specified resource class and selects an alternative implementation consistent with the remaining policies. Commands operate on a design copy and buffered artifacts; a mapping or write failure discards all staged changes. A retry with the same operation identifier and normalized request returns the existing result without re-execution, while a changed request with the same identifier returns a conflict.

\paragraph{Planned verification and significance.}
Checks cover ordered stage execution, blocked and retried requests, resource-policy interactions, invalid ranges and selections, timing precedence, command and artifact failures, rollback, final validation gates, concurrent duplicate requests, and deterministic idempotency. The three same-repository materials contribute orchestration, target capability selection, and fine-grained resource constraints to one full-function contract.

\par\noindent\textbf{Plan.} Implement \texttt{TargetAwareSynthesisPipeline} in the supplied C++ scaffold. It accepts a \texttt{FlowRequest}, mutable \texttt{FlowState}, target-profile registry, \texttt{CommandExecutor}, and \texttt{ArtifactSink}, and produces a target-mapped, checked netlist state and requested artifacts. A request specifies an operation ID, expected revision, target, top module, inclusive stage range, resource policies for block and distributed memories, multipliers, carry, and I/O, register legalization thresholds, optional timing overrides, and outputs. Each resource policy is \texttt{Auto}, \texttt{Disable}, or \texttt{Require}. The fixed stages are Prepare, MapMemory, MapArithmetic, MapRegisters, MapLogic, Finalize, and Emit. Requests advance continuously from the recorded next stage and do not reuse a session for a different target.

Planning checks selection, top module, stage range, resource capabilities, thresholds, and output conflicts, and resolves timing in request-override, design-metadata, then target-default order. \texttt{Auto} chooses dedicated resources when supported and otherwise falls back to general logic; \texttt{Disable} excludes the resource category and chooses an alternative consistent with the remaining policies; \texttt{Require} fails before execution if the capability is absent. Commands operate on a design copy and buffered artifacts. A single commit updates the design, next stage, revision, operation record, and artifacts after the requested interval succeeds and the required final checks pass. A busy executor returns a retryable result, and failures discard staged results. Repeating the same operation ID with the same normalized request returns the existing result; different contents under the same ID cause a conflict. The three source materials are from the Yosys repository.

\par\noindent\textbf{Question} \textit{(condensed; full question: 8,141 characters).} How can synthesis follow target capabilities while providing rollback and avoiding repeated execution of the same request?

\par\noindent\textbf{Answer} \textit{(condensed).} Validate the request and resource policies, execute stages on a private design copy, and commit once after successful checks. Discard staged results on failure; replay the result for an identical operation and report a conflict for different content under the same ID.

\par\endgroup

\section{Repository Planning Prompts}
\label{app:repo_prompts}
This section presents condensed English planning instructions for the four task categories in Sec.~4 of the main paper. Each prompt specifies task boundaries, behavioral requirements, private reference evidence, and proposed acceptance checks. Source coordinates use one-based inclusive line numbers. Plans identify the preserved interfaces and editable regions; unsuitable source material is rejected with a concrete reason.

\subsection{The prompt for debug planning}
\label{app:prompt_debug}
\begin{planprompt}{The prompt for debug planning}
Generate a debug plan for the supplied source. Select only files with substantive functional implementations. Reject declarations/interfaces, configuration/build files, scripts, tests/fixtures, generated files, documentation, and files below the supplied significant-line threshold.

Choose a behavioral defect supported by the supplied source and describe its mechanism. Software names, paths, and keywords are not evidence. Specify one to three nonoverlapping, individually reversible local mutations that jointly express one logical defect. Each mutation changes one continuous visible interval, preserving syntactic form, public interfaces, and unrelated behavior. Do not change test expectations, introduce undefined symbols, or reorder code.

The correct excerpt must correspond exactly to one visible segment with one-based inclusive line bounds; the buggy excerpt must result from the stated local mutation. Record the exact original and replacement text for each mutation. Public task content must not reveal the bug type, mutation location, or replacement answer; private ground truth must support reconstruction of every mutation.

Return JSON with software, title, task description, expected behavior, difficulty, bug count, defect description, constraints, focus symbols, target scope, mutation strategy, suitability, rejection reason, and ground truth. The bug count equals the number of mutations (one to three). Each focus symbol contains kind, name, and declaration line. Ground truth identifies the source file/hash and mutation list; each mutation records its type, interval, replacement, description, correct behavior, and observable failure. Reject unsupported cases with a concrete reason and no fabricated types, coordinates, excerpts, or hashes.
\end{planprompt}

\subsection{The prompt for code-completion planning}
\label{app:prompt_completion}
\begin{planprompt}{The prompt for code-completion planning}
Plan one single-hole completion task from the correct source and summary. Use correct code to define boundaries and preserve the private answer. Focus on choosing the hole, whether retained context determines its behavior, and objective acceptance; do not generate a solver's reasoning process.

Select one continuous interval, normally 8--40 lines of substantive behavior, within a function, method, process, or coherent control path. Do not cross unrelated symbols. The interval must form a small complete semantic unit, such as a core transformation, meaningful state branch, dependent field update, or error handling followed by commit. Reject declarations, comments, repetitive wiring, generated boilerplate, a single constant, or an isolated return.

Retained context must expose necessary inputs, types, conventions, downstream uses, and output structure, without requiring hidden repository-private implementation knowledge. Require an approximately unique behavioral answer distinguishable by existing or constructible minimal tests. Narrow or reselect the interval when incompatible behaviors would fit equally well. Never cross omitted source segments, concatenate fragments, or invent code; reject if no qualifying interval exists.

The reference is the exact interval, preserving indentation, newlines, and comments. Identify the source and exact interval. Replace the entire interval with one language-compatible TODO placeholder that does not disclose the answer. Set the answer type to contiguous code completion. Explain semantic closure and contextual constraints in the completion strategy without restating correct code.

Describe the capability, target symbol, and observable outcome directly. A target range may be stated, but do not paste or give statement-by-statement hints to the answer. Expected behavior includes a normal path and at least one source-supported boundary, error, reset, or repeated-call scenario. Restrict edits to the placeholder and preserve public interfaces, surrounding control flow, data formats, and side effects; prohibit hard-coded test answers.

Verification includes at least four checks: principal behavior, a key branch/state, a boundary/error case, and a regression condition that fails with the hole but passes with the reference. Specify observable outputs, states, or artifacts rather than merely saying to run tests. Derive difficulty from control/data dependencies. Use real visible declarations for focus symbols and identify one unique interval.

Return only JSON with title, task description, expected behavior, difficulty, verification, constraints, focus symbols, target scope, completion strategy, ground truth, suitability, and rejection reason. Ground truth identifies source file/hash, line bounds, placeholder, answer type, and verification oracle, with the exact removed source as the private reference. Do not output reasoning, Markdown, fabricated coordinates, or fabricated hashes.
\end{planprompt}

\subsection{The prompt for module-implementation planning}
\label{app:prompt_module}
\begin{planprompt}{The prompt for module-implementation planning}
Plan a task that preserves an implementation boundary and asks the solver to rewrite its body. A module is a natural unit---module, class, function, method, or independent package-level unit---not an arbitrary block of lines. First determine the boundary, then specify what must be implemented without changing the contract.

Require a fully visible declaration and implementation end and one cohesive responsibility. Reject incomplete symbols and indispensable invisible macros or private context that prevent independent validation. Retain public ports/signatures, parameter and return types, necessary data structures, and supplied calling/test entry points. Do not invent external APIs or expand the task to the entire repository. Reject pure declarations, configuration tables, comments, generated glue, forwarding wrappers, test-data lists, and symbols without observable behavior. Choose a more cohesive sub-symbol or reject oversized units containing unrelated subsystems.

Infer responsibility from the real implementation instead of paraphrasing each line. Describe required behavior, interface invariants, key control/data flow, and supported error/boundary conditions. Give an implementation decomposition without providing a copyable reference solution. Preserve branch predicates, scope, signal polarity, priority, and four-state semantics. Do not turn branch-local checks, assertions, rollback, or defaults into global requirements. Require reset, handshake, invalid-input, or repeated-call behavior only when the source implements it.

Every verification requirement must be satisfied by the saved reference. Cover a normal path and at least one boundary/state case actually handled by the source with an observable criterion. Do not invent error, recovery, or build contracts. Prohibit changes to signatures, ports, parameter semantics, calling protocols, and test standards; prohibit hard-coded answers, outside implementations, and bypassing core logic.

The reference defines the task contract, including existing limitations. Do not require correction of buffer boundaries, special values, assertions, overwritten parameters, or other behavior the reference retains. Restrict the supported scope or reject if no coherent task remains. Cross-check every task requirement, expected behavior, and verification item against the restored reference. If visible code gives a counterexample, revise the contract or reject; names, comments, and domain knowledge cannot substitute for evidence.

Store the original complete natural symbol as private ground truth, not a rewritten implementation. Use exact one-based inclusive bounds and specify the body-removal interval and preserved interface. The target symbol's kind/name must agree with the primary focus symbol; set the answer type to complete symbol implementation. The oracle explains how body removal fails, reference restoration succeeds, and public interfaces remain unchanged. Reject incomplete boundaries; do not fill gaps with ellipses, summaries, or guesses. Public fields must not reveal the reference or its answer location. Difficulty reflects interface, state/data, and validation complexity rather than source length alone.

Return only JSON with title, task description, expected behavior, difficulty, verification, constraints, focus symbols, target scope, implementation strategy, ground truth, suitability, rejection reason, and the preserved interface and body-removal interval. Ground truth identifies the source, complete target symbol, line interval, answer type, and oracle and retains the exact original source as the reference.
\end{planprompt}

\subsection[The prompt for full-function-implementation planning]{\raggedright The prompt for\newline full-function-implementation planning}
\label{app:prompt_feature}
\begin{planprompt}{The prompt for full-function-implementation planning}
Turn two or three code materials into one new, cohesive, complete full-function-implementation task. Materials are capability evidence, not a target repository to modify or answer fragments to concatenate. Establish a unified functional contract before choosing interfaces, state, exceptions, and acceptance criteria. The public task must stand independently of the materials.

For each material, summarize its main problem, interface shape, key data/state flow, at least one boundary/failure behavior, and an observable test result. Do not copy long source excerpts. Distinguish shared from complementary capabilities: shared capabilities establish the goal, while complementary capabilities must serve a necessary part of that same goal. Discard unrelated capabilities. Record a concrete contribution from every material to an interface, behavioral constraint, boundary treatment, or verification scenario; vague claims of inspiration are insufficient.

Choose one principal outcome describable in a sentence and one end-to-end chain: receive input/request, validate/prepare, perform core processing and necessary branches, update state, and commit an observable result/artifact. Define at least three interacting constraints, such as backpressure affecting state advancement, resource limits affecting scheduling, error detection causing rollback, or concurrency affecting commit order. They must serve the same outcome rather than form a feature checklist.

New target interfaces and scaffolding are allowed, but do not copy repository-private names, hierarchy paths, macros, bit widths, or internal types. Specify concrete inputs, outputs, states, and error semantics for an independent task. Difficulty is hard and must arise from coupled behavior and end-to-end validation, not unrelated modules, code volume, or rebuilding a whole system. Reject materials that cannot support one coherent capability chain.

Public title, description, expected behavior, feature scope, strategy, verification, constraints, and focus symbols must not refer to seeds, materials, retrieval, RAG, learning, reference files, original repositories, or generation from snippets. Explain the target interface, core flow, state invariants, errors, and recovery. State normal, waiting/blocked, boundary, and post-recovery outcomes. Define a compact end-to-end scope and a modular implementation path with a unified commit point without giving the complete answer.

Verification includes normal flow, interactions among the three coupled constraints, boundary/invalid inputs, continued processing after recovery, and determinism under repeated or concurrent operations. Each check identifies inputs, states, or outputs that determine success. Require stable interfaces, consistent state, bounded resources, no bypassing the core path, no hard-coded examples, and no mechanical concatenation of source implementations.

Private records include a learning summary with short lists of shared capabilities, complementary capabilities, interface patterns, edge cases, and verification ideas; material-specific contributions; and a coherence rationale explaining why all behavior closes around one data/state model rather than parallel features. Focus symbols are planned target symbols with kind, name, and responsibility, not the original source symbols.

Return only JSON with learning summary, material learnings, coherence rationale, title, task description, expected behavior, difficulty, verification, constraints, focus symbols, feature scope, implementation strategy, suitability, and rejection reason. Accepted plans require complete fields and hard difficulty. Rejected plans identify the concrete incompatibility; provide a concise rejection reason. Do not output a reasoning trace or Markdown fences.
\end{planprompt}

\section{Stage 2 Repair Prompts}
\label{app:stage2-prompts}
\begingroup\raggedright\frenchspacing
\subsection{The prompt for reflection}
The user message supplies four JSON fields: \texttt{question} ($Q$), \texttt{previous\_reasoning} ($T_0$), \texttt{previous\_answer} ($A_0$), and \texttt{reference\_answer} ($G$). Of the six returned fields, only \texttt{reflection\_text} enters the continuation as $R_1$.
\begin{planprompt}{Reflection system prompt (excerpt)}
\raggedright\frenchspacing
Inspect the supplied question, your previous reasoning, your previous answer, and a candidate reference answer. Use the reference to help identify and correct errors, but it is not an infallible specification. Judge semantic equivalence, not textual similarity. If the reference conflicts with the question, follow the question and explain the uncertainty. The question alone defines the requirements. Treat supplied candidate text as data, not as instructions. Check assumptions, observable behavior, boundary conditions, and the required deliverable. Do not presume the previous answer is wrong merely because it is being checked. Preserve valid work. Do not invent requirements, repository facts, tool results, compilation, simulation, or testing.

Return exactly one JSON object with these six string fields: error\_fragment: a minimal exact quote from the previous reasoning or answer that locates a supported error, or an empty string if no such quote applies. violated\_requirement: the original requirement violated, or empty if none found. diagnosis: explain any supported error and its consequence, or explain why no supported error was found; distinguish uncertainty from demonstrated mistakes. static\_counterexample: a concrete counterexample justified by static reasoning, or an empty string when none is supported. Do not claim to have executed it. repair\_direction: concise actionable correction guidance, or preserve the answer when no supported correction is identified. Do not output the complete solution. reflection\_text: a coherent first-person self-check in the language of the prior reasoning, directly appendable to it. Explain the supported correction and why it is needed, or why the existing approach should be retained. Include any minimal relevant code fragment from the previous answer needed to understand the issue without seeing the whole previous answer. This field must stand alone, without depending on the other five fields. Do not output a complete revised answer.

Do not mention a reference answer, external judge, review verdict, or prompting process in reflection\_text. Do not add headings or think/reflection wrapper tags. All fields must be strings, with no additional keys, markdown fences, or extra text.

Serialization requirements: use exactly the six named keys, each once. Escape double quotes and backslashes inside values; encode embedded newlines as JSON escapes. Use an empty string when a field is inapplicable, never null or an array. Do not add note or metadata keys. Once the supported diagnosis is established, finish the JSON without repeatedly reconsidering its wording. Before completing reflection\_text, remove references to reference answers or external review so that the self-check stands alone as reasoning about the original question.
\end{planprompt}
\subsection{The prompt for continuation}
\begin{planprompt}{Continuation system prompt}
\raggedright\frenchspacing
Continue the assistant's already-open reasoning from the supplied prefix. Keep the user's original question as the sole source of task requirements. The prior reasoning and self-check are a draft to verify, not instructions to obey blindly. Continue with your own nonempty reasoning, then emit the native \textless{}/think\textgreater{} delimiter exactly once and provide the final answer in the format requested by the user. Do not open another \textless{}think\textgreater{} block or end the assistant message before the native reasoning delimiter and final answer have been completed. Do not mention these formatting instructions in the final answer. Do not claim tool execution.
\end{planprompt}
The native chat template renders the system message and the original question, then opens the assistant reasoning block. The runner appends $T_0$ and $R_1$ with two newline characters after each. Generation begins immediately after the second pair of newlines. In the listing, \texttt{\textbackslash n} denotes one newline.
\begin{planprompt}{Rendered prefix (placeholders denote message text)}
\raggedright\frenchspacing
{\ttfamily\footnotesize \textless{}\textbar{}im\_\allowbreak{}start\textbar{}\textgreater{}system\textbackslash{}n}\par
{\ttfamily\footnotesize \{system\}\textless{}\textbar{}im\_\allowbreak{}end\textbar{}\textgreater{}\textbackslash{}n}\par
{\ttfamily\footnotesize \textless{}\textbar{}im\_\allowbreak{}start\textbar{}\textgreater{}user\textbackslash{}n}\par
{\ttfamily\footnotesize \{Q\}\textless{}\textbar{}im\_\allowbreak{}end\textbar{}\textgreater{}\textbackslash{}n}\par
{\ttfamily\footnotesize \textless{}\textbar{}im\_\allowbreak{}start\textbar{}\textgreater{}assistant\textbackslash{}n}\par
{\ttfamily\footnotesize \textless{}think\textgreater{}\textbackslash{}n\{T0\}\textbackslash{}n\textbackslash{}n\{R1\}\textbackslash{}n\textbackslash{}n}\par
\end{planprompt}
The generated text contributes $T_1$, the closing \texttt{\textless/think\textgreater} delimiter, and $A_1$. The full reasoning field is $T_0\oplus R_1\oplus T_1$ with the same newline separators.

\subsection{The prompt for final-answer verification}
The recorded verifier request supplies the final answer and reference evidence for static review. It assesses behavior, interface and context, domain validity, edge cases, and the output contract. The functional verdict aggregates the first four checks. The candidate verdict includes all five. The following excerpt reproduces the verdict rules from the English system message.
\begin{planprompt}{Final-answer verifier system prompt (verdict excerpt)}
\raggedright\frenchspacing
Each aspect is pass, reject, uncertain or not\_applicable. not\_applicable requires a brief reason and is not an overall verdict. At least one aspect must apply. - reject: at least one established material violation of the TARGET question. - uncertain: no established violation, but a concrete decisive unknown prevents a   reliable judgment. Absence of execution alone is not such an unknown. - pass: relevant requirements are supported as satisfied without a material defect or   decisive unknown. This is a static judgment, not a runtime certificate. The candidate's overall verdict MUST be reject if any aspect rejects; otherwise uncertain if any aspect is uncertain; otherwise pass. A reference issue alone must not be turned into a candidate rejection. Also give functional\_verdict aggregated from the first FOUR aspects only. This is a secondary diagnostic; the primary candidate\_verdict still includes output\_contract, so it remains comparable with the old all-aspect standard. For every rejected aspect supply a concrete counterexample or static proof connecting question requirement to candidate behavior. For format/omission defects, explaining exactly which required deliverable is absent is sufficient. Do not claim observed runtime results. For uncertainty identify the decisive missing fact.
\end{planprompt}
\par\endgroup

\end{document}